%% file: main.tex
\ifdefined\XeTeXrevision\else\pdfoutput=1\fi
\documentclass[letterpaper, 10pt, conference]{IEEEtran}
\IEEEoverridecommandlockouts

\ifdefined\XeTeXrevision
  \usepackage{fontspec}
\else
  \usepackage[T1]{fontenc}
  \usepackage{mathptmx}
\fi

\usepackage{cite}
\usepackage{amsmath,amssymb,amsfonts}
\usepackage{graphicx}
\usepackage{booktabs}
\usepackage{xcolor}
\usepackage{array}
\usepackage{multirow}
\usepackage{url}
\usepackage[hidelinks]{hyperref}

\graphicspath{{figures/}}
\let\oldabstract\abstract
\let\endoldabstract\endabstract
\renewenvironment{abstract}{\oldabstract\bfseries}{\endoldabstract}

\title{\LARGE\bfseries V2W: Vision-Guided Precision Dexterous\\Manipulation via Weight-Space Programming}

\author{Haochen Liu$^{*}$, Xing Liu$^{*}$, Yaowen Hu, Zhenyu Zou, Shichuang Wang, and Cheng Cheng$^{\dagger}$\\[2pt]
Huazhong University of Science and Technology%
\thanks{$^{*}$Equal contribution.}%
\thanks{$^{\dagger}$Corresponding author. Email: \texttt{M202573722@hust.edu.cn}.}%
}

\begin{document}

\maketitle
\thispagestyle{empty}
\pagestyle{empty}

\begin{abstract}
\input{sections/00_abstract}
\end{abstract}

\section{Introduction}
\input{sections/01_introduction}

\section{Related Work}
\input{sections/02_related_work}

\section{Problem Statement}
\input{sections/03_problem_statement}

\section{Method}
\input{sections/04_method}

\section{Experiments}
\input{sections/05_experiments}

\section{Discussion and Limitations}
\input{sections/06_discussion}

\IEEEtriggeratref{24}
\bibliographystyle{IEEEtran}
\bibliography{references}

\end{document}

%% file: sections/00_abstract.tex
Vision-guided precision dexterous manipulation demands tight coupling between open-world visual perception and geometrically accurate closed-loop control. Recent weight-space programming methods enable foundation models to synthesize neural controllers without gradient training, yet existing approaches operate blind on fixed scene geometry because reasoning models cannot construct pixel-level visual encoders from scratch. We introduce \textbf{V2W}, a training-free, three-stage framework that integrates modular visual foundation models with weight-space programming for closed-loop visual manipulation. First, a frozen, model-agnostic visual front end extracts structured 3D geometric representations and continuous object tracks from onboard camera streams without task-specific fine-tuning. Second, a multimodal foundation model synthesizes the initial architecture and weights of a stateful neural policy from task semantics, robot kinematics, and grounded visual geometry, encoding motion trajectories and alignment priors before physical interaction. Third, across physical rollouts, the foundation model inspects multimodal execution feedback offline to diagnose errors and revise policy weights and structure, requiring no demonstrations, reward functions, simulators, or gradient updates while remaining entirely outside the online control loop. Validated on a physical 6-DoF manipulator performing precision three-prong power-plug insertion under randomized placements, orientations, clutter, and execution perturbations, a single frozen V2W controller achieves an 80.0\% blind insertion success rate by round five and 95.5\% by round fourteen.

%% file: sections/01_introduction.tex
Precision dexterous manipulation in unstructured physical environments requires robots to interpret arbitrary object configurations visually while executing geometrically accurate, contact-aware closed-loop control. Prevailing visuomotor paradigms, including imitation learning~\cite{zhao2023act,chi2023diffusion} and vision-language-action models~\cite{kim2024openvla,intelligence2025pi05}, acquire policies by fitting neural networks to large teleoperation datasets via gradient optimization. Despite strong progress on coarse manipulation, these policies remain data-intensive and fragile under spatial pose shifts, visual occlusion, and millimeter-scale assembly tolerances.

To bypass task-specific policy training, recent efforts transfer foundation-model reasoning to robotics via code generation~\cite{liang2023cap,lu2026aspire} or keypoint-constrained planning~\cite{fang2024moka,huang2024rekep}. Although effective for high-level orchestration, these approaches rely on explicit programmatic rules, discrete recovery logic, or external trajectory optimizers that separate reasoning from continuous closed-loop control. Weight-space programming~\cite{wang2026wisp} offers a compelling alternative in which a foundation model directly constructs and revises neural policy weights from physical rollouts without demonstrations or gradient updates. Yet existing weight-space synthesis operates blind without live visual feedback and hard-codes fixed scene geometry into the policy weights. Extending weight-space programming to open-world visual manipulation poses a fundamental dilemma: reasoning models cannot synthesize pixel-level visual encoders from scratch, whereas falling back on hand-crafted visual heuristics compromises generality.

\begin{figure}[t]
  \centering
  \includegraphics[width=\columnwidth]{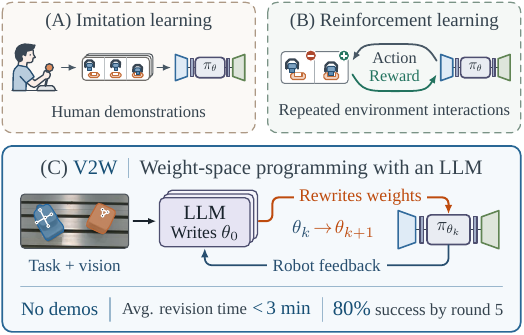}
  \caption{\textbf{Overview of the V2W paradigm.} Unlike (A)~imitation learning from expert demonstrations or (B)~reinforcement learning via scalar rewards and extensive training, (C)~V2W couples frozen open-world visual perception with foundation-model weight-space programming, directly synthesizing and iteratively revising closed-loop neural policy weights from real-world execution feedback without demonstrations or gradient updates.}
  \label{fig:teaser}
\end{figure}

In this work, we introduce \textbf{V2W}, a training-free, three-stage framework that resolves this dilemma by unifying frozen modular visual perception with weight-space programming. As illustrated in Fig.~\ref{fig:teaser}, V2W establishes a slow-fast control architecture whose sole interface between offline reasoning and online execution is the neural policy itself. Rather than asking a foundation model to generate raw visual networks or emit online action commands, V2W delegates open-world perception to a frozen, model-agnostic visual front end that extracts structured 3D geometric tracks directly from onboard observations. Grounded in this visual representation alongside task semantics and robot kinematics, a multimodal foundation model compiles an initial stateful neural controller in weight space and subsequently refines both its topology and weights offline from physical rollout evidence. During deployment, the foundation model exits the control loop entirely, leaving a single compact frozen policy to sustain fast closed-loop visual servoing and contact stabilization across arbitrary object poses.

We validate V2W directly on a physical 6-DoF manipulator performing precision three-prong power-plug insertion across randomized tabletop placements, large orientations, visual clutter, and active external perturbations. Without demonstrations, simulators, reward engineering, or gradient optimization, V2W synthesizes a single frozen neural policy that achieves an 80.0\% blind insertion success rate by round five and reaches 95.5\% by round fourteen.

In summary, our main contributions are threefold:
\begin{itemize}
  \item We introduce V2W, a training-free, three-stage framework that unites frozen modular visual perception with weight-space programming, decoupling offline foundation-model reasoning from fast online closed-loop visuomotor control without demonstrations, gradient optimization, reward design, or task simulators.
  \item We establish a model-agnostic geometric interface between frozen 3D visual perception and scratch neural policy synthesis, anchoring initial closed-loop weights in grounded 3D landmarks and robot kinematics to generalize across randomized object placements and orientations.
  \item We formulate an offline multimodal refinement loop in which a foundation model diagnoses physical execution traces and revises policy topology, internal memory, and numerical weights in response to occlusion, contact uncertainty, and unforeseen perturbations, raising real-robot blind insertion success from 80.0\% by round five to 95.5\% by round fourteen.
\end{itemize}

%% file: sections/02_related_work.tex
\subsection{Visuomotor Policy Learning}
End-to-end visuomotor learning trains neural policies through gradient optimization over expert demonstrations or interaction rollouts. Imitation learning methods such as ACT~\cite{zhao2023act} and Diffusion Policy~\cite{chi2023diffusion} capture fine-grained manipulation skills from human teleoperation trajectories, while generalist vision-language-action models, including RT-2~\cite{brohan2023rt2}, OpenVLA~\cite{kim2024openvla}, $\pi_0$~\cite{black2024pi0}, and $\pi_{0.5}$~\cite{intelligence2025pi05}, leverage cross-embodiment pretraining for broader semantic generalization. Complementary reinforcement learning approaches acquire contact-rich behaviors directly from interaction, spanning sim-to-real transfer for dexterous reorientation and tight-tolerance assembly~\cite{andrychowicz2020learning,narang2022factory,tang2023industreal} as well as residual and sample-efficient real-world learning~\cite{johannink2019residual,schoettler2020deep,luo2024serl,luo2025hilserl}. Across both paradigms, obtaining high-precision closed-loop controllers remains constrained by large demonstration or sample budgets, reward engineering, human intervention, and fragility to spatial pose shifts under tight assembly tolerances.

\subsection{Foundation-Model Robot Agents}
To avoid task-specific policy training, foundation models have been applied to transfer semantic understanding and physical reasoning into robotic control. Early efforts ground language instructions in predefined skill affordances or hierarchical low-level controllers~\cite{ahn2022saycan,shi2025hirobot}, while spatial reasoning frameworks translate visual cues into value maps and keypoint constraints for motion planning~\cite{huang2023voxposer,fang2024moka,huang2024rekep}. A parallel line synthesizes executable robot programs and iterative skill libraries, progressing from Code as Policies~\cite{liang2023cap} to agentic skill discovery frameworks such as CaP-X~\cite{fu2026capx}, ASPIRE~\cite{lu2026aspire}, and EnPIRE~\cite{xiao2026enpire}. More recently, robot-use agents including OpenRUA~\cite{chu2026openrua} and Native-RUA~\cite{wang2026nativerua} enable multimodal coding agents to operate robots through native software interfaces and subgoal programs. Although effective for open-ended reasoning and task sequencing, these agents often incur online query latency or depend on brittle programmatic state machines and decoupled motion planners that struggle to sustain continuous, contact-aware closed-loop precision.

\subsection{Weight-Space Programming}
Weight-space programming introduces a training-free paradigm in which large language models inspect, edit, and synthesize raw neural network parameters rather than relying on gradient descent~\cite{takehi2026sparks}. Building on this foundation, rapid research has explored its generality across machine learning and scientific computing, spanning capability analyses and benchmarks~\cite{hu2026exploringwsp,marasini2026weightbench}, autonomous self-rewriting of language model weights for reasoning and self-repair~\cite{fan2026rewrite}, synthesis of interpretable transformers and neural encoding models~\cite{mehta2026iwsp}, and formal verification of weight-programmed policies via model checking~\cite{gross2026verification}. More recently, weight-space reasoning has expanded into robotic control, including linguistic and numerical policy search~\cite{zhou2026prompted}, targeted weight-space repair of pretrained robot foundation models~\cite{coelho2026repair}, cross-embodiment humanoid transfer via agentic weight editing~\cite{chen2026agentmimic}, and scratch synthesis of closed-loop dexterous hand policies from physical rollouts~\cite{wang2026wisp}. Existing robotic weight-space approaches, however, either patch pretrained networks or operate blind without live visual input, baking fixed scene geometry into the policy weights. V2W addresses this gap by uniting a frozen, model-agnostic visual perception front end with vision-grounded initial weight synthesis and feedback-driven iterative weight refinement, enabling training-free, closed-loop visual precision manipulation across arbitrary object poses.

%% file: sections/03_problem_statement.tex
\begin{figure*}[t]
  \centering
  \includegraphics[width=\textwidth]{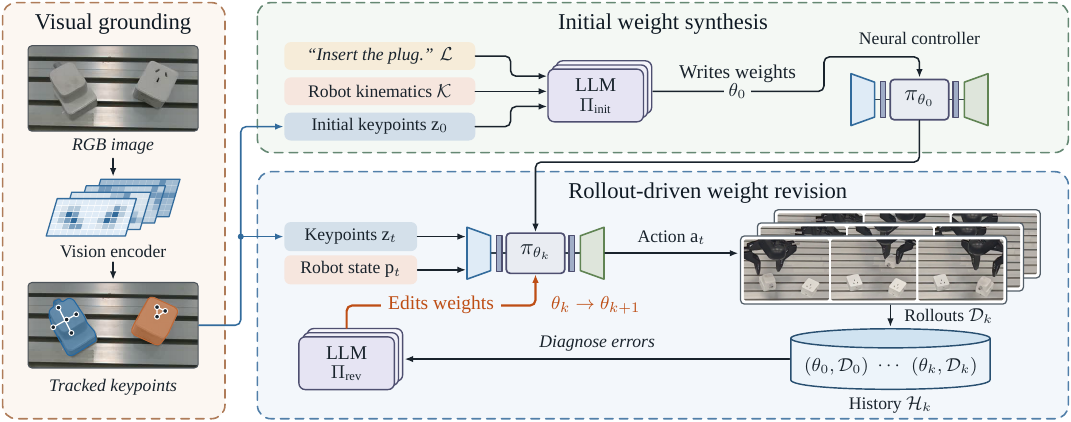}
  \caption{\textbf{Three-stage V2W architecture.} First, a frozen visual front end grounds and continuously tracks task-relevant keypoints $\mathbf{z}_t$ from onboard camera observations without fine-tuning. Second, a foundation model $\Pi_{\mathrm{init}}$ synthesizes initial controller weights $\theta_0$ offline from task semantics $\mathcal{L}$, robot kinematics $\mathcal{K}$, and initial geometry $\mathbf{z}_0$. Third, the frozen policy $\pi_{\theta_k}$ executes online closed-loop control from live keypoints $\mathbf{z}_t$ and proprioceptive state $\mathbf{p}_t$ while logging execution traces $\mathcal{D}_k$ into the diagnostic history $\mathcal{H}_k$; offline between batches, $\Pi_{\mathrm{rev}}$ diagnoses physical errors from $\mathcal{H}_k$ and directly rewrites policy weights $\theta_k \rightarrow \theta_{k+1}$.}
  \label{fig:system}
\end{figure*}

We study direct weight-space synthesis of a closed-loop visuomotor controller for precision robotic manipulation in unstructured physical environments. Each execution episode starts from a randomized scene configuration $\mathbf{s}_0 \sim \rho_0$ with varying object placements and orientations, and may encounter unforeseen physical disturbances during execution. At discrete control steps $t = 0, \dots, T-1$, the robot receives an onboard multimodal observation $\mathbf{o}_t = (\mathbf{I}_t, \mathbf{p}_t)$ consisting of RGB-D visual streams $\mathbf{I}_t$ and proprioceptive feedback $\mathbf{p}_t$, and executes a continuous action $\mathbf{a}_t$ computed by a frozen neural controller $\pi_\theta$:
\begin{equation}\label{eq:policy_io}
  \mathbf{o}_t = (\mathbf{I}_t, \mathbf{p}_t), \qquad \mathbf{a}_t = \pi_\theta(\mathbf{o}_{0:t}),
\end{equation}
where $\theta$ denotes the complete executable controller specification, jointly defining its directed neural topology, internal state-memory layout, and static numerical weight matrices. The manipulation task is specified by a natural-language instruction $\mathcal{L}$ paired with a binary completion criterion $S(\tau \mid \mathcal{L}) \in \{0, 1\}$ over the resulting physical trajectory $\tau$, together with the robot kinematic model $\mathcal{K}$.

Rather than fitting $\theta$ to expert demonstrations or searching parameters through gradient-based trial and error, we formulate controller construction as iterative offline weight-space synthesis and physical debugging:
\begin{equation}\label{eq:objective}
  \bigl(\mathcal{L},\; \mathcal{K},\; \mathcal{H}_k\bigr) \;\longmapsto\; \theta_{k+1}, \qquad k = 0, \dots, N-1,
\end{equation}
where $\mathcal{H}_k$ archives previously synthesized controller specifications alongside raw multimodal execution records $\mathcal{D}_i$ comprising visual frames, proprioceptive trajectories, and executed actions. Within a tight budget of $N$ offline diagnostic revisions, the objective is to produce a single frozen neural controller $\pi_{\theta^\star}$ that reliably satisfies $S(\tau \mid \mathcal{L}) = 1$ across arbitrary initial configurations $\mathbf{s}_0 \sim \rho_0$ and runtime perturbations, while executing online purely from live sensor observations without foundation-model queries or external motion planners.

Achieving direct visual controller synthesis in weight space presents three core challenges. First, generalizing across randomized object placements requires live visual feedback, yet a reasoning foundation model cannot construct pixel-level visual encoders directly in weight space. Second, translating physical task semantics and kinematic constraints into an executable neural topology, memory allocation, and numerical weight specification $\theta$ is severely underdetermined without structured geometric grounding. Third, real-world precision assembly introduces unmodeled contact resistance, near-contact visual occlusion, and unexpected external disturbances, demanding a diagnostic mechanism capable of attributing physical failures from raw execution records and rewriting the responsible neural circuits directly in weight space within only a handful of revisions.

%% file: sections/04_method.tex
V2W addresses the three challenges in Section~III by treating visuomotor controller construction as direct neural synthesis and physical debugging in weight space, organized across three coupled stages as illustrated in Fig.~\ref{fig:system} and summarized in Algorithm~1.

\subsection{Frozen Modular Visual Perception}
A foundation model cannot hand-write convolutional or attention kernels over raw image pixels, yet reverting to hand-crafted visual detectors compromises open-world generality. V2W resolves this bottleneck by delegating pixel-level perception to a frozen, model-agnostic visual front end $\Phi$ that exposes physically interpretable geometric coordinates as structured input channels for weight-space programming. Any off-the-shelf frozen vision foundation models for open-world segmentation, feature correspondence, and continuous point tracking~\cite{ravi2024sam2,oquab2024dinov2,liu2024groundingdino,karaev2024cotracker3} can instantiate $\Phi$ without fine-tuning.

Conditioned on task semantics $\mathcal{L}$, the foundation model declaratively specifies a minimal set of functional landmarks on the manipulated object and target receptacle. Keeping all visual parameters strictly frozen, $\Phi$ grounds these 2D landmarks, lifts them into metric 3D coordinates via depth back-projection using factory camera intrinsics and nominal camera-to-robot extrinsics, and tracks them continuously throughout execution to produce a compact, pose-equivariant geometric state:
\begin{equation}\label{eq:stage1}
  \mathbf{z}_t = \Phi(\mathbf{I}_{0:t}) = \bigl(\mathbf{v}_0,\; \mathbf{v}_t^{\mathrm{tr}},\; \boldsymbol{\nu}_t\bigr),
\end{equation}
where $\mathbf{v}_0$ encodes initial global 3D object and target geometry in the robot base frame, $\mathbf{v}_t^{\mathrm{tr}}$ captures live relative 3D landmark trajectories in the end-effector frame, and $\boldsymbol{\nu}_t$ carries explicit visibility indicators. Expressing task geometry across both base and tool-centric frames decouples scene-level placement variation from local fine alignment, while explicit visibility channels allow the synthesized neural weights to detect near-contact occlusion and transient visual disturbances directly.

\subsection{Vision-Grounded Initial Weight Synthesis}
Given the structured geometric interface exposed by $\Phi$, V2W bypasses random parameter initialization and data-driven pretraining entirely. A multimodal foundation model $\Pi_{\mathrm{init}}$ compiles task semantics $\mathcal{L}$, robot kinematics $\mathcal{K}$, and grounded initial visual geometry $\mathbf{z}_0$ directly into an executable initial neural controller specification:
\begin{equation}\label{eq:stage2}
  \theta_0 = \Pi_{\mathrm{init}}\!\left(\mathcal{L},\; \mathcal{K},\; \mathbf{z}_0\right).
\end{equation}
Without simulators, demonstration datasets, or gradient descent, $\Pi_{\mathrm{init}}$ constructs the directed neural computation graph, allocates internal state-memory channels, and populates all static weight matrices offline.

Conceptually, this synthesis step operates as a geometric compiler from physical priors into weight space. Coordinate transforms, spatial approach trajectories, multi-landmark orientation constraints, and phase transitions are compiled directly into skip-connected linear and nonlinear neural layers. Consequently, $\theta_0$ encodes coherent closed-loop visuomotor structure prior to any physical trial. Because all object and target locations enter online through the pose-equivariant visual channels $\mathbf{z}_t$, the compiled weights compute relative geometric feedback laws rather than memorizing fixed tabletop coordinates, naturally adapting across randomized placements and orientations.

\begin{figure}[t]
\centering
\begin{tabular}{@{}p{0.96\columnwidth}@{}}
\toprule
\textbf{Algorithm 1:} V2W Neural Synthesis and Physical Revision \\
\midrule
\textbf{Input:} Task $\mathcal{L}$, kinematics $\mathcal{K}$, frozen front end $\Phi$, revision budget $N$. \\
1:\; \textbf{Visual Interface:} Ground declarative 3D landmarks in frozen front end $\Phi$. \\
2:\; \textbf{Initial Synthesis:} Compile initial topology, memory layout, and weights $\theta_0 = \Pi_{\mathrm{init}}(\mathcal{L}, \mathcal{K}, \mathbf{z}_0)$ and initialize archive $\mathcal{H}_{-1} \leftarrow \emptyset$. \\
3:\; \textbf{Physical Diagnosis and Rewriting:} \\
4:\; \textbf{for} offline revision $k = 0, \dots, N-1$ \textbf{do} \\
5:\; \quad Execute frozen $(\Phi, \pi_{\theta_k})$ on real hardware to record diagnostic traces $\mathcal{D}_k$. \\
6:\; \quad Archive specification and evidence $\mathcal{H}_k \leftarrow \mathcal{H}_{k-1} \cup \{(\theta_k, \mathcal{D}_k)\}$. \\
7:\; \quad Attribute physical failure modes from $\mathcal{H}_k$ and rewrite controller $\theta_{k+1} = \Pi_{\mathrm{rev}}(\mathcal{L}, \mathcal{K}, \mathcal{H}_k)$. \\
8:\; \textbf{end for} \\
\textbf{Output:} Frozen stateful neural controller $\pi_{\theta^\star}$. \\
\bottomrule
\end{tabular}
\end{figure}

\subsection{Diagnostic Weight-Space Revision}
Static kinematic and geometric priors compiled into $\theta_0$ cannot fully capture physical effects encountered only during real-world contact, such as millimeter-scale insertion friction, rotational polarity ambiguity, near-contact visual occlusion, or external disturbances. V2W closes this physical reality gap through offline diagnostic weight rewriting rather than statistical parameter search. In each round, the frozen controller $\pi_{\theta_k}$ is verified directly on physical hardware across varied object layouts, recording onboard imagery, proprioceptive trajectories, contact cues, and executed actions as diagnostic evidence $\mathcal{D}_k$. Between rounds, $\Pi_{\mathrm{rev}}$ inspects the cumulative diagnostic archive $\mathcal{H}_k$ and rewrites the controller specification directly in weight space:
\begin{equation}\label{eq:stage3}
  \theta_{k+1} = \Pi_{\mathrm{rev}}\!\left(\mathcal{L},\; \mathcal{K},\; \mathcal{H}_k\right), \qquad \mathcal{H}_k = \bigl\{(\theta_i, \mathcal{D}_i)\bigr\}_{i=0}^{k}.
\end{equation}

Unlike black-box trial-and-error tuning that infers scalar updates from aggregate scores, $\Pi_{\mathrm{rev}}$ performs explicit causal error attribution over multimodal execution records, pinpointing whether an unsuccessful attempt stemmed from residual lateral offset, yaw polarity mismatch, occlusion-induced landmark dropout, or contact binding. Guided by this physical diagnosis, the foundation model performs targeted circuit-level edits directly in weight space: modifying alignment gains and bias weights $w_{ij} \rightarrow w'_{ij}$, expanding skip-connected hidden pathways, allocating additional recurrent memory channels to latch pre-occlusion target geometry, or refining declarative landmark queries without altering any frozen visual weights. Through successive diagnostic rewrites, visual re-anchoring after occlusion, compliant local probing under contact resistance, and protective fault halting are directly compiled into fixed neural weights rather than layered as external rule-based scripts. Moreover, decoupling the declarative visual interface from the diagnostic archive provides a natural pathway toward cross-object and multi-skill generalization as revision budgets and visual contexts expand.

\begin{figure*}[t]
  \centering
  \includegraphics[width=\textwidth]{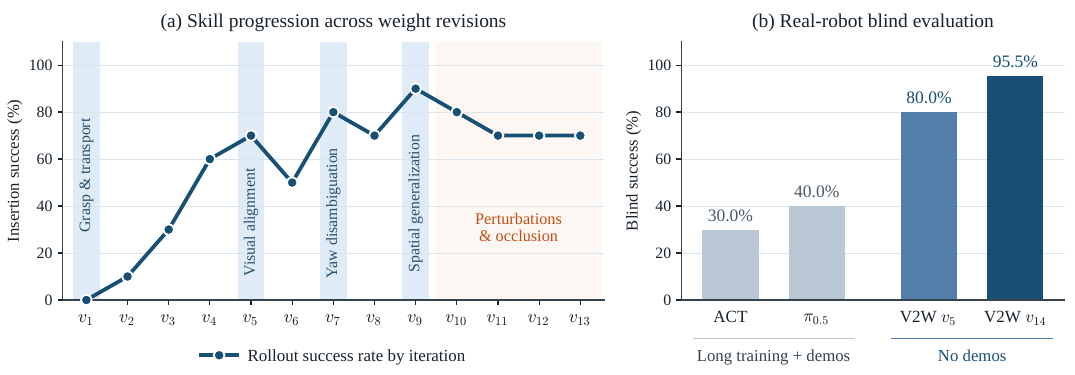}
  \caption{\textbf{Iterative skill progression and real-robot blind evaluation.} (a)~Insertion success rate across development batches from initial policy $v_1$ through $v_{13}$, tracing the emergence of visual alignment, yaw disambiguation, spatial generalization, and robustness under active perturbations and occlusions in late rounds. (b)~Independent real-robot blind evaluation comparing demonstration-trained ACT and fine-tuned $\pi_{0.5}$ at a fixed socket pose against single frozen V2W policies $v_5$ and $v_{14}$ evaluated across randomized object poses without demonstrations.}
  \label{fig:comparison}
\end{figure*}

\subsection{Closed-Loop Neural Policy Execution}
During deployment, the foundation model exits the control loop completely and no external motion planner is invoked. The frozen visual front end $\Phi$ streams structured 3D geometric observations $\mathbf{z}_t$ into the fixed neural controller $\pi_{\theta^\star}$, which jointly fuses recent visual geometry, proprioceptive feedback $\mathbf{p}_t$, and an explicit internal memory state $\mathbf{m}_t$ in a single lightweight forward pass:
\begin{equation}\label{eq:exec}
  (\mathbf{a}_t, \mathbf{m}_{t+1}) = \pi_{\theta^\star}\!\left(\mathbf{z}_{t-H+1:t},\; \mathbf{p}_{t-H+1:t},\; \mathbf{m}_t\right).
\end{equation}
Unlike programmatic controllers that depend on brittle discrete branches for anticipated edge cases, representing the controller as a continuous stateful neural graph enables smooth interpolation across arbitrary intermediate poses and perturbations. Explicit recurrent memory channels $\mathbf{m}_t$ allow the frozen weights to latch verified 3D landmark alignment and local contact references across near-contact visual occlusion, uniting fast visual servoing with compliant contact stabilization inside one compact neural policy.

%% file: sections/05_experiments.tex
Our experiments, summarized in Fig.~\ref{fig:comparison}, investigate three research questions: (1)~Without demonstrations, gradient optimization, or simulators, how rapidly does V2W acquire precision manipulation skills from scratch through iterative weight-space refinement? (2)~How does a single frozen V2W policy compare with demonstration-trained visuomotor baselines in blind evaluation across randomized object poses? (3)~How does the synthesized neural policy respond online to near-contact visual occlusion and unforeseen external perturbations?

\subsection{Experimental Setup}
We evaluate V2W directly on a physical 6-DoF AgileX PiPER robot equipped with a parallel gripper and a wrist-mounted Intel RealSense D405 RGB-D camera, without a simulator or external camera array. The frozen visual front end $\Phi$ is instantiated with off-the-shelf open-world segmentation, feature correspondence, and online point-tracking models~\cite{ravi2024sam2,oquab2024dinov2,liu2024groundingdino,karaev2024cotracker3} without task-specific fine-tuning, relying solely on factory camera intrinsics and nominal camera-to-robot extrinsics.

\begin{figure}[t]
  \centering
  \includegraphics[width=\columnwidth]{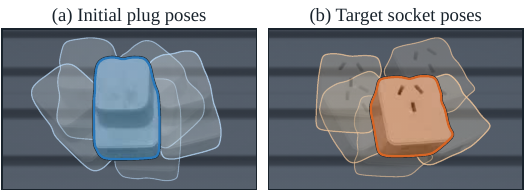}
  \caption{\textbf{Randomized pose coverage in real-robot blind evaluation.} Highlighted silhouettes indicate a paired initial plug pose and target socket pose from a single trial, overlaid with lighter representative contours from additional trials to illustrate spatial shifts and yaw rotations across (a)~initial plug placements and (b)~target socket placements.}
  \label{fig:workspace}
\end{figure}

For precision three-prong power-plug insertion, we randomize the tabletop placements and yaw orientations of both the plug and target socket (Fig.~\ref{fig:workspace}), incorporating large rotations, left--right spatial swaps, tabletop clutter, and active execution perturbations. The robot must localize both objects, grasp and reorient the plug, align the prongs within millimeter-scale clearance, overcome internal contact resistance, release, and autonomously withdraw. A blind evaluation trial succeeds only when the plug remains securely seated in the target socket after autonomous withdrawal.

On the identical hardware platform, we compare V2W against two representative demonstration-trained visuomotor baselines: \textbf{ACT}~\cite{zhao2023act}, trained from scratch on 150 real-robot teleoperation demonstrations, and \textbf{$\pi_{0.5}$}~\cite{intelligence2025pi05}, a generalist vision-language-action model fine-tuned on the same 150 demonstrations. Both baselines are evaluated at a \emph{fixed} socket pose, whereas V2W requires no demonstrations or gradient updates and evaluates a single frozen policy blind across randomized object placements and orientations.

\subsection{Emergence of Skills Across Weight Revisions}
Denoting the offline-synthesized initial policy $\pi_{\theta_0}$ as $v_1$ and each revised policy $\pi_{\theta_k}$ as $v_{k+1}$, Fig.~\ref{fig:comparison}a traces insertion success across development batches from $v_1$ through $v_{13}$, whose final batch guides the thirteenth offline revision yielding $v_{14}$. Consistent with prior observations in weight-space policy synthesis~\cite{wang2026wisp}, the initial policy $v_1$ generated purely offline from visual geometry and robot kinematics already captures macroscopic task structure, achieving an 80.0\% grasping and transport rate in its first physical rollout batch. Full insertion, however, remains at 0\% because nominal approach priors cannot satisfy millimeter-scale clearances or stabilize contact.

Across early physical rounds, iterative diagnosis of rollout video and proprioceptive traces bridges this precision gap directly in weight space. By coupling live pre-insertion visual verification, plug-to-socket yaw alignment, and contact-aware insertion control inside fixed neural weights, V2W rapidly lifts randomized development performance and reaches an \textbf{80.0\%} blind insertion success rate by round five at $v_5$.

Later revisions expand spatial generalization and physical resilience. Resolving rotational polarity ambiguity and strengthening spatial re-localization across large pose variations and left--right swaps lifts randomized development success to 90.0\%. When active wrist-camera occlusions, dynamic target displacements, and physical plug disturbances are introduced in late development batches, nominal batch scores settle around 70.0\%--80.0\%, yet each failure exposes boundary conditions that reinforce recurrent occlusion memory and dynamic recovery, culminating in the final frozen policy $v_{14}$.

\begin{figure}[t]
  \centering
  \includegraphics[width=\columnwidth]{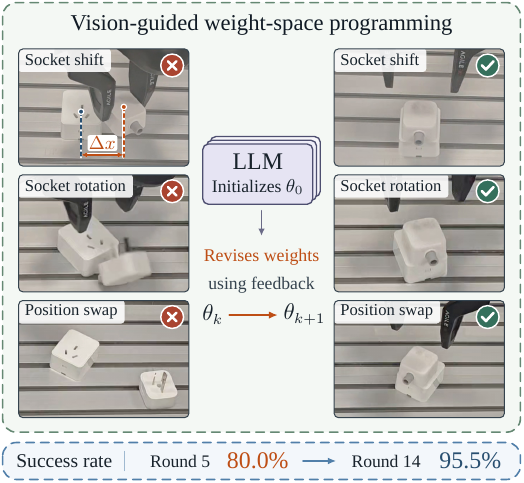}
  \caption{\textbf{Failure-to-success progression across randomized layouts.} Representative paired trials under socket shifts, socket rotations, and left--right position swaps contrast early contact failures on the left, including residual lateral offset $\Delta x$, against clean autonomous insertions after iterative weight refinement on the right, alongside independent blind evaluation rates at rounds five and fourteen.}
  \label{fig:trials}
\end{figure}

Fig.~\ref{fig:trials} illustrates representative failure-to-success contrasts across shifted sockets, rotated sockets, and left--right position swaps. In early trials, subtle lateral alignment offsets $\Delta x$, rotational polarity errors, or swapped spatial layouts stall the prongs at initial contact; diagnosing these physical failure modes directly from multimodal rollout feedback drives targeted weight revisions that achieve clean, autonomous seating in subsequent rounds. Across all thirteen offline weight revisions from $v_1$ to $v_{14}$, diagnostic reasoning and policy synthesis require an average of under three minutes per revision, excluding physical robot execution and independent evaluation.

\subsection{Comparison with Demonstration-Trained Baselines}
Table~\ref{tab:main} and Fig.~\ref{fig:comparison}b summarize the blind real-robot comparison. Even with 150 teleoperation demonstrations and a fixed target socket, ACT and fine-tuned $\pi_{0.5}$ attain insertion success rates of only 30.0\% and 40.0\%, respectively. Under tight prong-to-slot clearances, minor approach drift readily stalls the prongs at initial contact, and open-loop action chunking lacks geometrically anchored closed-loop correction to recover.

\begin{table}[t]
\centering
\caption{Real-Robot Comparison on Three-Prong Power-Plug Insertion}
\label{tab:main}
\footnotesize
\setlength{\tabcolsep}{2.4pt}
\begin{tabular*}{\columnwidth}{@{\extracolsep{\fill}}lccccc@{}}
\toprule
Method & Demos & Grad. & Round & Socket Pose & Success (\%) \\
\midrule
ACT~\cite{zhao2023act} & 150 & Yes & -- & Fixed & 30.0 \\
$\pi_{0.5}$~\cite{intelligence2025pi05} & 150 & Yes & -- & Fixed & 40.0 \\
\midrule
V2W ($v_5$) & 0 & No & 5 & Random & 80.0 \\
\textbf{V2W ($v_{14}$)} & \textbf{0} & \textbf{No} & \textbf{14} & \textbf{Random} & \textbf{95.5} \\
\bottomrule
\end{tabular*}
\end{table}

Without demonstrations, gradient updates, or online foundation-model queries, a single frozen V2W policy already doubles fine-tuned $\pi_{0.5}$ at 80.0\% on randomized layouts by round five, and reaches \textbf{95.5\%} at $v_{14}$ across randomized placements, large yaw rotations, and left--right swaps. V2W outperforms fine-tuned $\pi_{0.5}$ by 55.5 percentage points and ACT by 65.5 percentage points under strictly harder randomized conditions. Because 3D visual geometry is coupled directly into closed-loop neural weights rather than memorized from fixed demonstration trajectories, spatial generalization transfers naturally across arbitrary tabletop configurations.

\begin{figure*}[t]
  \centering
  \includegraphics[width=\textwidth]{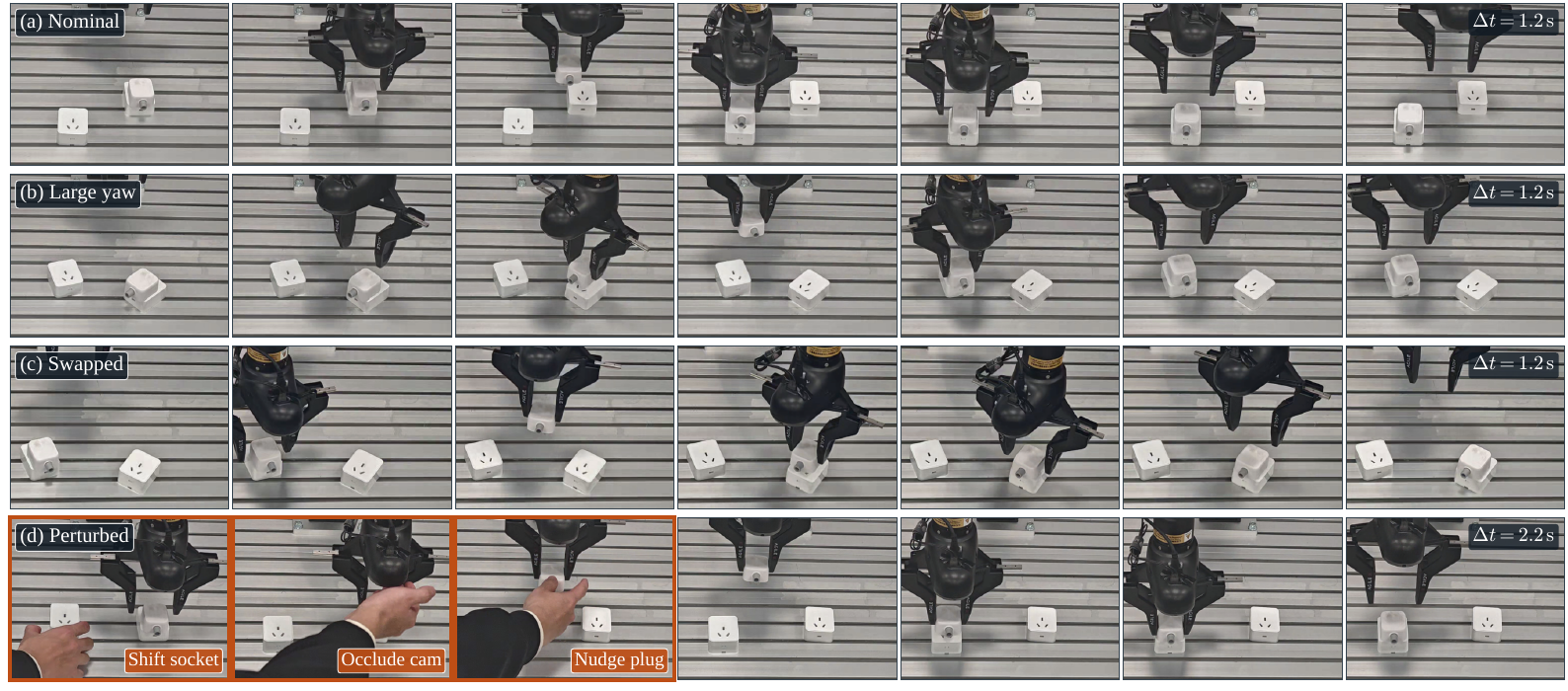}
  \caption{\textbf{Closed-loop real-robot rollouts executed by a single frozen V2W policy $v_{14}$ without online foundation-model queries.} (a)~Nominal autonomous insertion across diagonal placement, (b)~large-yaw rotated insertion, (c)~left--right swapped and rotated layout, and (d)~continuous recovery under three consecutive external perturbations: mid-grasp socket displacement, temporary wrist-camera occlusion, and mid-air disturbance of the held plug.}
  \label{fig:perturbation}
\end{figure*}

\subsection{Online Resilience to Occlusion and Perturbations}
Fig.~\ref{fig:perturbation} presents representative real-robot rollouts executed by the same frozen $v_{14}$ policy without online foundation-model intervention. Across nominal diagonal placements (Fig.~\ref{fig:perturbation}a), large yaw rotations (Fig.~\ref{fig:perturbation}b), and left--right swapped layouts (Fig.~\ref{fig:perturbation}c), the controller smoothly grasps, reorients, aligns, and seats the plug before withdrawing autonomously. Under severe online interventions (Fig.~\ref{fig:perturbation}d), where an operator shifts the target socket during grasping, briefly covers the wrist camera during transport, and physically nudges the grasped plug mid-air, the policy unifies live visual tracking with recurrent state memory and proprioceptive feedback to ride through transient visual loss, re-localize the displaced socket once visibility returns, compensate for in-hand displacement, and complete insertion cleanly.

The same closed-loop mechanism governs near-contact occlusion during routine insertion across randomized poses. During final descent, the grasped plug housing and gripper fingers completely obscure the target slots in the wrist camera view; relying on target geometry latched in recurrent memory alongside in-hand tracking and proprioceptive cues, the frozen controller transitions smoothly from visual servoing to contact-guided seating and autonomous release. In the rare unsuccessful blind rollouts, residual lateral alignment error at initial contact triggers protective halting rather than forced pressing, preventing unsafe collisions or hardware damage throughout evaluation.

%% file: sections/06_discussion.tex
We introduced \textbf{V2W}, a training-free, three-stage framework that integrates frozen modular visual perception with weight-space programming for vision-guided precision dexterous manipulation. By anchoring initial neural policy weights in 3D visual geometry and robot kinematics and iteratively refining both topology and weights from multimodal execution feedback, V2W decouples offline foundation-model reasoning from fast online closed-loop control without demonstrations, gradient optimization, reward engineering, or simulators. Validated directly on physical hardware, a single frozen V2W policy achieves an 80.0\% blind insertion success rate by round five and 95.5\% by round fourteen across randomized placements, large orientations, tabletop clutter, and unforeseen perturbations, substantially outperforming demonstration-trained visuomotor baselines evaluated at a fixed target pose.

Despite these encouraging results, several limitations remain. First, our current hardware study focuses on a single rigid precision assembly task and relies on visual perception combined with robot proprioceptive feedback; extending to ultra-delicate or visually unobservable contact transitions may benefit from richer contact sensing. Second, grounding control through structured 3D geometric tracks from a frozen visual front end is well suited to rigid objects, yet remains susceptible to severe specular reflections, transparent surfaces, and highly deformable objects lacking stable geometric correspondences. Third, because policy refinement depends on offline foundation-model reasoning over accumulated rollout histories, synthesis time grows with diagnostic complexity, and policies refined over a limited revision budget can still encounter edge cases under extreme disturbances far outside observed experience.

An exciting direction for future work is investigating how richer execution histories, expanded revision budgets, and broader declarative visual interfaces unlock cross-object and cross-task generalization, extending the unified V2W paradigm to diverse connectors, varied rigid objects, and general pick-and-place or multi-stage assembly skills. Organizing synthesized controllers into reusable and composable weight-space skill libraries offers a promising path toward general-purpose, training-free embodied manipulation.

%% file: main.bbl
\begin{thebibliography}{10}
\providecommand{\url}[1]{#1}
\csname url@samestyle\endcsname
\providecommand{\newblock}{\relax}
\providecommand{\bibinfo}[2]{#2}
\providecommand{\BIBentrySTDinterwordspacing}{\spaceskip=0pt\relax}
\providecommand{\BIBentryALTinterwordstretchfactor}{4}
\providecommand{\BIBentryALTinterwordspacing}{\spaceskip=\fontdimen2\font plus
\BIBentryALTinterwordstretchfactor\fontdimen3\font minus
  \fontdimen4\font\relax}
\providecommand{\BIBforeignlanguage}[2]{{%
\expandafter\ifx\csname l@#1\endcsname\relax
\typeout{** WARNING: IEEEtran.bst: No hyphenation pattern has been}%
\typeout{** loaded for the language `#1'. Using the pattern for}%
\typeout{** the default language instead.}%
\else
\language=\csname l@#1\endcsname
\fi
#2}}
\providecommand{\BIBdecl}{\relax}
\BIBdecl

\bibitem{zhao2023act}
T.~Z. Zhao, V.~Kumar, S.~Levine, and C.~Finn, ``Learning fine-grained bimanual
  manipulation with low-cost hardware,'' in \emph{Robotics: Science and Systems
  (RSS)}, 2023.

\bibitem{chi2023diffusion}
C.~Chi, S.~Feng, Y.~Du, Z.~Xu, E.~Cousineau, B.~Burchfiel, and S.~Song,
  ``Diffusion policy: Visuomotor policy learning via action diffusion,'' in
  \emph{Robotics: Science and Systems (RSS)}, 2023.

\bibitem{kim2024openvla}
M.~J. Kim, K.~Pertsch, S.~Karamcheti, T.~Xiao, A.~Balakrishna, S.~Nair,
  R.~Rafailov, E.~Foster, G.~Lam, P.~Sanketi \emph{et~al.}, ``{OpenVLA}: An
  open-source vision-language-action model,'' in \emph{Conference on Robot
  Learning (CoRL)}, 2024.

\bibitem{intelligence2025pi05}
{Physical Intelligence}, K.~Black, N.~Brown, J.~Darpinian, K.~Dhabalia,
  D.~Driess, A.~Esmail, M.~Equi, C.~Finn \emph{et~al.}, ``$\pi_{0.5}$: A
  vision-language-action model with open-world generalization,'' \emph{arXiv
  preprint arXiv:2504.16054}, 2025.

\bibitem{liang2023cap}
J.~Liang, W.~Huang, F.~Xia, P.~Xu, K.~Hausman, B.~Ichter, P.~Florence, and
  A.~Zeng, ``Code as policies: Language model programs for embodied control,''
  in \emph{IEEE International Conference on Robotics and Automation (ICRA)},
  2023, pp. 9493--9500.

\bibitem{lu2026aspire}
R.~Lu, Y.~Wu, E.~Kou, H.~Lin, L.~Fu, W.~Xiao, A.~Mandlekar, Y.~Xu, G.~Shi,
  K.~Goldberg \emph{et~al.}, ``{ASPIRE}: Agentic skills discovery for
  robotics,'' \emph{arXiv preprint arXiv:2607.00272}, 2026.

\bibitem{fang2024moka}
K.~Fang, F.~Liu, P.~Abbeel, and S.~Levine, ``{MOKA}: Open-vocabulary robotic
  manipulation through mark-based visual prompting,'' in \emph{Robotics:
  Science and Systems (RSS)}, 2024.

\bibitem{huang2024rekep}
W.~Huang, C.~Wang, Y.~Li, R.~Zhang, and L.~Fei-Fei, ``{ReKep}: Spatio-temporal
  reasoning of relational keypoint constraints for robotic manipulation,'' in
  \emph{Conference on Robot Learning (CoRL)}, 2024.

\bibitem{wang2026wisp}
Z.~Wang, H.~Wu, F.~Yang, and D.~Berenson, ``{WISP}: Dexterous manipulation
  policies from scratch via weight space programming,'' \emph{arXiv preprint
  arXiv:2612.29333}, 2026.

\bibitem{brohan2023rt2}
A.~Brohan, N.~Brown, J.~Carbajal, Y.~Chebotar, X.~Chen, K.~Choromanski,
  T.~Ding, D.~Driess, A.~Dubey, C.~Finn \emph{et~al.}, ``{RT-2}:
  Vision-language-action models transfer web knowledge to robotic control,'' in
  \emph{Conference on Robot Learning (CoRL)}, 2023.

\bibitem{black2024pi0}
K.~Black, N.~Brown, D.~Driess, A.~Esmail, M.~Equi, C.~Finn, N.~Fusai, L.~Groom,
  K.~Hausman, B.~Ichter \emph{et~al.}, ``$\pi_0$: A vision-language-action flow
  model for general robot control,'' \emph{arXiv preprint arXiv:2410.24164},
  2024.

\bibitem{andrychowicz2020learning}
M.~Andrychowicz, B.~Baker, M.~Chociej, R.~J{\'o}zefowicz, B.~McGrew,
  J.~Pachocki, A.~Petron, M.~Plappert, G.~Powell, A.~Ray \emph{et~al.},
  ``Learning dexterous in-hand manipulation,'' \emph{The International Journal
  of Robotics Research (IJRR)}, vol.~39, no.~1, pp. 3--20, 2020.

\bibitem{narang2022factory}
Y.~Narang, K.~Storey, I.~Akinola, M.~Macklin, P.~Reist, L.~Wawrzyniak, Y.~Guo,
  A.~Moravanszky, G.~State, M.~Lu, A.~Handa, and D.~Fox, ``{Factory}: Fast
  contact for robotic assembly,'' in \emph{Robotics: Science and Systems
  (RSS)}, 2022.

\bibitem{tang2023industreal}
B.~Tang, M.~A. Lin, I.~Akinola, A.~Handa, G.~S. Sukhatme, F.~Ramos, D.~Fox, and
  Y.~Narang, ``{IndustReal}: Transferring contact-rich assembly tasks from
  simulation to reality,'' in \emph{Robotics: Science and Systems (RSS)}, 2023.

\bibitem{johannink2019residual}
T.~Johannink, S.~Bahl, A.~Nair, J.~Luo, A.~Kumar, M.~Loskyll, J.~A. Ojea,
  E.~Solowjow, and S.~Levine, ``Residual reinforcement learning for robot
  control,'' in \emph{IEEE International Conference on Robotics and Automation
  (ICRA)}, 2019, pp. 6023--6029.

\bibitem{schoettler2020deep}
G.~Schoettler, A.~Nair, J.~Luo, S.~Bahl, J.~A. Ojea, E.~Solowjow, and
  S.~Levine, ``Deep reinforcement learning for industrial insertion tasks with
  visual inputs and natural rewards,'' in \emph{IEEE/RSJ International
  Conference on Intelligent Robots and Systems (IROS)}, 2020, pp. 5548--5555.

\bibitem{luo2024serl}
J.~Luo, Z.~Hu, C.~Xu, Y.~L. Tan, J.~Berg, A.~Sharma, S.~Schaal, C.~Finn,
  A.~Gupta, and S.~Levine, ``{SERL}: A software suite for sample-efficient
  robotic reinforcement learning,'' in \emph{IEEE International Conference on
  Robotics and Automation (ICRA)}, 2024.

\bibitem{luo2025hilserl}
J.~Luo, C.~Xu, J.~Wu, and S.~Levine, ``Precise and dexterous robotic
  manipulation via human-in-the-loop reinforcement learning,'' \emph{Science
  Robotics}, vol.~10, no. 105, p. eads5033, 2025.

\bibitem{ahn2022saycan}
M.~Ahn, A.~Brohan, N.~Brown, Y.~Chebotar, O.~Cortes, B.~David, C.~Finn, C.~Fu,
  K.~Gopalakrishnan, K.~Hausman \emph{et~al.}, ``Do as i can, not as i say:
  Grounding language in robotic affordances,'' in \emph{Conference on Robot
  Learning (CoRL)}, 2022.

\bibitem{shi2025hirobot}
L.~X. Shi, B.~Ichter, M.~R. Equi, L.~Ke, K.~Pertsch, Q.~Vuong, J.~Tanner,
  A.~Walling, H.~Wang, N.~Fusai \emph{et~al.}, ``Hi robot: Open-ended
  instruction following with hierarchical vision-language-action models,'' in
  \emph{International Conference on Machine Learning (ICML)}, 2025.

\bibitem{huang2023voxposer}
W.~Huang, C.~Wang, R.~Zhang, Y.~Li, J.~Wu, and L.~Fei-Fei, ``{VoxPoser}:
  Composable 3d value maps for robotic manipulation with language models,'' in
  \emph{Conference on Robot Learning (CoRL)}, 2023.

\bibitem{fu2026capx}
L.~Fu, J.~Yu, K.~El-Refai, E.~Kou, H.~Xue, H.~Huang, W.~Xiao, G.~Wang, D.~Niu,
  F.-F. Li \emph{et~al.}, ``{CaP-X}: A framework for benchmarking and improving
  coding agents for robot manipulation,'' \emph{arXiv preprint
  arXiv:2603.22435}, 2026.

\bibitem{xiao2026enpire}
W.~Xiao, J.~Xie, T.~Zhang, H.~Lin, L.~Fu, H.~Xue, J.~Lu, Y.~Yang, C.~Dai,
  Z.~Wang \emph{et~al.}, ``{EnPIRE}: Agentic robot policy self-improvement in
  the real world,'' \emph{arXiv preprint arXiv:2606.19980}, 2026.

\bibitem{chu2026openrua}
Z.~Chu, E.~T. Barr, C.~Le~Goues, P.~O'Hearn, M.~Harman, F.~Sarro, and H.~Ye,
  ``{OpenRUA}: Robot-use agents are zero-shot visuomotor policies,''
  \emph{arXiv preprint arXiv:2610.02459}, 2026.

\bibitem{wang2026nativerua}
Z.~Wang, B.~Wang, Z.~Wang, R.~Qian, G.~Chen, F.~Xie, X.~Tang, Y.~Li, Y.~Zhou,
  X.~Lai \emph{et~al.}, ``{Native-RUA}: Learning to use robots beyond action
  policies,'' \emph{arXiv preprint arXiv:2612.28879}, 2026.

\bibitem{takehi2026sparks}
R.~Takehi, J.~Teoh, A.~Zhang, and O.~Khattab, ``Sparks of weight-space
  programming: {LLMs} can natively read and write neural network weights,''
  \url{https://rikiyat.github.io/blog/weight-space-programming/}, Nov. 2026,
  technical blog post.

\bibitem{hu2026exploringwsp}
J.~Hu, C.~Tang, W.~Li, H.~Zhu, C.-M. Feng, Q.~Zhang, Y.~Chen, and M.~Hu,
  ``Exploring weight-space programming: Capabilities, generalization, and
  limitations,'' \emph{arXiv preprint arXiv:2611.09382}, 2026.

\bibitem{marasini2026weightbench}
A.~Marasini, B.~Khadka, and N.~Rahimi, ``{WeightBench}: Evaluating language
  models as weight-space programmers,'' \emph{arXiv preprint arXiv:2611.18553},
  2026.

\bibitem{fan2026rewrite}
J.~Fan, N.~He, C.~Yang, A.~Mao, X.~Zhu, C.~Cheng, K.~Liang, S.~Shen, Z.~Li,
  R.~Guo, and G.~Liu, ``Language models can rewrite their own weights,''
  \emph{arXiv preprint arXiv:2611.21885}, 2026.

\bibitem{mehta2026iwsp}
Y.~Mehta, C.~Singh, W.-J. Xu, R.~J. Antonello, A.~Flinker, N.~Mesgarani, M.~F.
  Bonner, N.~Jojic, and J.~Gao, ``Interpretable weight-space programming builds
  transparent transformers and brain encoding models,'' \emph{arXiv preprint
  arXiv:2611.18114}, 2026.

\bibitem{gross2026verification}
D.~Gross, ``Weight-space programming of policies and their verification via
  model checking,'' \emph{arXiv preprint arXiv:2611.11604}, 2026.

\bibitem{zhou2026prompted}
Y.~Zhou, S.~Grover, M.~El~Mistiri, K.~Kalirathinam, P.~Kerhalkar, S.~Mishra,
  N.~Kumar, S.~Gaurav, O.~Aran, and H.~Ben~Amor, ``Prompted policy search:
  Reinforcement learning through linguistic and numerical reasoning in
  {LLMs},'' in \emph{Advances in Neural Information Processing Systems
  (NeurIPS)}, vol.~38, 2026, pp. 23\,538--23\,592.

\bibitem{coelho2026repair}
K.~Coelho and E.~Solowjow, ``Weight-space programming for targeted repair of
  robot foundation models,'' \emph{arXiv preprint arXiv:2611.31715}, 2026.

\bibitem{chen2026agentmimic}
J.~Chen, T.~Nguyen, Y.~Wang, and D.~Seita, ``{AgentMimic}: Cross-embodiment
  transfer for humanoid whole-body control with agentic weight editing,''
  \emph{arXiv preprint arXiv:2612.12289}, 2026.

\bibitem{ravi2024sam2}
N.~Ravi, V.~Gabeur, Y.-T. Hu, R.~Hu, C.~Ryali, T.~Ma, H.~Khedr, R.~R{\"a}dle,
  C.~Rolland, L.~Gustafson \emph{et~al.}, ``{SAM 2}: Segment anything in images
  and videos,'' \emph{arXiv preprint arXiv:2408.00714}, 2024.

\bibitem{oquab2024dinov2}
M.~Oquab, T.~Darcet, T.~Moutakanni, H.~Vo, M.~Szafraniec, V.~Khalidov,
  P.~Fernandez, D.~Haziza, F.~Massa, A.~El-Nouby \emph{et~al.}, ``{DINOv2}:
  Learning robust visual features without supervision,'' \emph{Transactions on
  Machine Learning Research (TMLR)}, 2024.

\bibitem{liu2024groundingdino}
S.~Liu, Z.~Zeng, T.~Ren, F.~Li, H.~Zhang, J.~Yang, Q.~Jiang, C.~Li, J.~Yang,
  H.~Su, J.~Zhu, and L.~Zhang, ``Grounding {DINO}: Marrying {DINO} with
  grounded pre-training for open-set object detection,'' in \emph{European
  Conference on Computer Vision (ECCV)}, 2024.

\bibitem{karaev2024cotracker3}
N.~Karaev, I.~Makarov, J.~Wang, N.~Neverova, A.~Vedaldi, and C.~Rupprecht,
  ``{CoTracker3}: Simpler and better point tracking by pseudo-labelling real
  videos,'' \emph{arXiv preprint arXiv:2410.11831}, 2024.

\end{thebibliography}
